\documentclass[journal]{IEEEtran}

\usepackage[T1]{fontenc}
\usepackage[utf8]{inputenc}
\usepackage[nocompress]{cite}
\usepackage{amsmath,amssymb,amsfonts}
\usepackage{graphicx}
\usepackage{booktabs}
\usepackage{array}
\usepackage{multirow}
\usepackage{xcolor}
\usepackage{textcomp}
\usepackage{url}
\usepackage[hidelinks]{hyperref}
\hypersetup{pdfauthor={Mohamed Alimoussa},
  pdftitle={What Sentinel-1 Adds to Dense Sentinel-2 Time Series for Canopy Height Mapping}}

\graphicspath{{figures/}}

\begin{document}
\bstctlcite{IEEEexample:BSTcontrol}%

\title{What Sentinel-1 Adds to Dense Sentinel-2\\
Time Series for Canopy Height Mapping}

\author{Mohamed~Alimoussa\\[0.2ex]
{\small Institut Cl\'ement Ader (ICA), Universit\'e de Toulouse, 31000 Toulouse, France,
\mbox{malimoussa@insa-toulouse.fr}}%
\thanks{This research did not receive any specific grant from funding agencies in the public, commercial, or
not-for-profit sectors.}}%

\markboth{IEEE Transactions on Geoscience and Remote Sensing}%
{Alimoussa: What Sentinel-1 Adds to Dense Sentinel-2 Time Series for Canopy Height Mapping}

\maketitle

\begin{abstract}
Deep networks trained on airborne laser scanning map canopy height from Sentinel-2 time series, but what Sentinel-1
C-band radar adds to such dense series, and from which acquisitions, is unclear. Our model, SCION, adds to one such
network, THREASURE-Net, a branch that pools every Sentinel-1 acquisition of the year by attention and injects it
through a gated residual. Main models were trained with three seeds at three French sites: a maritime-pine plantation, an oak %
forest amid farmland, and a mainly coniferous mountain forest. With twelve clear Sentinel-2 dates, %
radar lowered the mean absolute error from 1.79 to 1.52~m (15 percent), from 2.33 to 2.22~m (4.7 percent), and %
from 3.15 to 3.03~m (3.7 percent), respectively. Gains were largest in the tallest stands. With dates randomly %
removed in training, the gain grew as clear dates became scarce, to 23, 9.8, and 6.7 percent with one date. %
Retrained with radar from other locations, SCION was no better than without radar (oak site: one seed), so %
the gain requires location-matched radar, not added capacity. SCION also beat radar stacked as input bands (one seed). Radar restricted to the span of the %
Sentinel-2 dates kept about two thirds of the plantation gain, so that gain is not a seasonal artifact. At %
the oak site, it kept less than half of a smaller gain, and passes outside that span added the rest. Sentinel-1 can thus add %
information to dense Sentinel-2 series, even from the same months, especially with few clear dates.
Code: \url{https://github.com/medalimoussa/SCION}. %

\end{abstract}


\section{Introduction}\label{sec:intro}

Canopy height maps feed estimates of growing-stock volume and biomass, and annual maps follow forest growth and
disturbance~\cite{schwartz2023forms,schwartz2025retrieving}. Global maps extrapolate sparse spaceborne light
detection and ranging (LiDAR) footprints with optical imagery~\cite{potapov2021mapping,lang2023highresolution}.
National airborne LiDAR surveys measure height wall to wall: France's LiDAR HD program targets an average of %
10~points/m$^2$ over the whole country except French Guiana~\cite{ign2025programme}. Deep networks trained on such
data, among them THREASURE-Net~\cite{kalinicheva2026superresolved}, now map France from Sentinel-2 (S2) time series.

THREASURE-Net encodes at most 12 clear S2 dates from May to October with residual dense blocks and a temporal %
attention queried by the LiDAR acquisition date. Like any optical model, it depends on clear dates: series with
fewer than five dates are dropped. Its accuracy also falls more sharply above 25~m, which its authors relate to %
training imbalance or to the limits of S2 spectra. They name Sentinel-1 (S1) as future work for tall, structurally
complex stands~\cite{kalinicheva2026superresolved}. The C-band synthetic aperture radar (SAR) of
S1~\cite{torres2012gmes} sees through clouds and repeats each orbit every 12~days per satellite~\cite{esa2026s1mission}, %
so its passes cover the whole year. Its backscatter responds to forest biomass, most in the cross-polarized
channel~\cite{letoan1992relating}. Yet it saturates at low biomass~\cite{dobson1992dependence,imhoff1995radar} and
changes with moisture and leaf phenology~\cite{bruggisser2021potential,frison2018potential,ruetschi2018using}.
The THREASURE-Net authors argue that dense S2 phenology partly makes up for missing radar
information~\cite{kalinicheva2026superresolved}. Whether S1 still adds information to a dense S2 time series is
therefore an empirical question.

Most height models that use S1 stack yearly or seasonal composites with optical
inputs~\cite{schwartz2023forms,pauls2024estimating,schwartz2024highresolution,pauls2025capturing} or pair each S2
image with nearby S1 acquisitions~\cite{becker2023countrywide,boudras2025serah}. Where S1 was ablated, its gain was
small to moderate~\cite{becker2023countrywide,schwartz2024highresolution,dekeersmaecker2026mapping}, and the S2
time-series models closest to ours report no S1 ablation~\cite{boudras2025serah,pauls2025capturing}. To our
knowledge, two confounds also remain untested. First, ablations withhold S1 entirely, so when S1 enters through an
added branch, a gain may reflect the branch's capacity rather than radar information. We found no study that
retrains with uninformative radar, as remove-and-retrain does for feature importance~\cite{hooker2019benchmark}.
Second, year-round radar sees months that a May-to-October S2 series misses, so a gain may come from these months rather than from the
radar itself. Season tests have varied S1 alone~\cite{ge2023sentinel1}, S2 alone~\cite{pauls2025capturing}, or both
together~\cite{bermudez2026integrated}, but not the radar season and pass count with the S2 series held fixed.

We added to THREASURE-Net a per-pass S1 branch in which each pass of the LiDAR year becomes a token. An attention of
the trunk's design pools the passes per pixel, and a gated residual~\cite{arevalo2020gated,bachlechner2021rezero}
adds the result to the S2 features. We call the resulting model SCION, the horticultural term for a branch grafted
onto a rootstock; its components transfer designs from S1 and S2 crop
mapping~\cite{saintefaregarnot2022multimodal,ienco2019combining}. We evaluated it with LiDAR HD reference heights at three contrasting 20~km~$\times$~20~km sites in %
France. They hold near-continuous maritime-pine plantations (Landes), an oak forest in a farmland mosaic (Bouconne),
and a mainly coniferous mountain forest (G\'erardmer). The S2-only model and SCION were trained with and without random removal of S2 dates (three seeds each). Gains %
in test mean absolute error (MAE) were bootstrapped over seeds and 2~km test blocks, under a decision rule fixed %
before any result. We asked four questions: (Q1)~Does S1 lower the error with many and with few clear dates?
(Q2)~Does the gain come from radar information or from added capacity? (Q3)~Does the fusion route matter?
(Q4)~Which radar acquisitions carry the gain, those within the span of the S2 dates (the optical period) or the
others? Our contributions, one per question, are:
\begin{itemize}
\item \emph{SCION, a per-pass S1 branch for a dense S2 time-series model.} With all 12 clear dates, it lowered the test MAE by 15\% at Landes, 4.7\% at Bouconne, and 3.7\% %
at G\'erardmer, with 95\% intervals excluding zero. Trained with date removal, it gained 23\%, 9.8\%, and 6.7\% %
with a single date. The gain was largest in the continuous plantation and in the tallest stands (Q1).
\item \emph{A shuffled-S1 control for added capacity.} It adapts remove-and-retrain~\cite{hooker2019benchmark}, which measures information rather
than reliance~\cite{gat2021perceptual}. It was no better than the S2-only model at all three sites (one seed at
Bouconne), so the gain requires location-matched radar, not added capacity (Q2).
\item \emph{A comparison of fusion routes.} SCION beat early fusion, which stacks date-matched S1 as extra bands, by 0.15--0.26~m (one seed),
although early fusion also saw fewer radar passes (Q3). %
\item \emph{A radar season and pass-count test with the S2 series fixed.} Radar from the optical period alone kept about two thirds of the Landes gain but %
less than half of the smaller Bouconne gain (three seeds each). At G\'erardmer, it kept about four fifths (one %
seed, exploratory; Q4).
\end{itemize}

\section{Related Work}\label{sec:related}

\subsection{Canopy Height From Satellite Data}\label{sec:related-chm}

Most large-scale canopy-height maps are trained on sparse spaceborne LiDAR. Footprints of about 25~m from the Global %
Ecosystem Dynamics Investigation (GEDI)~\cite{dubayah2020global} label global maps made from Landsat time
series~\cite{potapov2021mapping}, single S2 images~\cite{lang2023highresolution}, and S1 and S2
composites~\cite{pauls2024estimating}. Dense airborne references instead supervised country-wide S2
mapping~\cite{lang2019countrywide}. In France, FORMS~\cite{schwartz2023forms} and the annual
FORMS-T~\cite{schwartz2025retrieving} map height from S1 and S2 with GEDI labels, and LiDAR HD supervises models on
1.5~m SPOT imagery~\cite{fogel2025opencanopy}. THREASURE-Net~\cite{kalinicheva2026superresolved} learns LiDAR HD %
height from S2 time series alone (Section~\ref{sec:intro}). Its authors name S1 as future work for tall, structurally
complex stands, where the S1-based FORMS-T did better at an independent site.

\subsection{C-Band SAR and Forest Structure}\label{sec:related-sar}

C-band backscatter is a weak proxy of forest structure that saturates early, near 20~t/ha~\cite{imhoff1995radar}. %
Over Landes pine, its range with biomass shrank from P- to C-band, with the cross-polarized channel the most
sensitive~\cite{letoan1992relating}. Many acquisitions partly compensate, through hyper-temporal
series~\cite{santoro2011retrieval} and multitemporal speckle filtering~\cite{quegan2001filtering}. The signal also depends on season and forest type: the ratio of S1
co-polarized (VV) to cross-polarized (VH) backscatter tracked deciduous phenology~\cite{frison2018potential}, and deciduous and spruce stands had opposite seasonal cycles
in VH~\cite{ruetschi2018using}.

\subsection{Fusing S1 With S2 for Height Mapping}\label{sec:related-fusion}

S1 has mostly entered height models as composites stacked with S2 at the
input~\cite{schwartz2023forms,pauls2024estimating,schwartz2024highresolution}, including one annual composite repeated
at every step of a monthly S2 model~\cite{pauls2025capturing}. SERA-H stacks each S2 date with the %
nearest ascending and descending S1 images within a 120-day window centered on the LiDAR HD %
flight~\cite{boudras2025serah}. A separate SAR encoder has processed nearby S1 acquisitions of one S2
image~\cite{becker2023countrywide}. Where S1 was ablated, its gain over optical inputs was small to moderate. With one %
S2 image, adding ascending and descending S1 lowered the MAE of airborne-LiDAR 95th-percentile height from 1.813 to %
1.697~m~\cite[Table~2]{becker2023countrywide}. In the Landes forest, which contains one of our sites, all S1 and S2 layers together
gave the best GEDI-trained map, though either sensor alone also did well~\cite{schwartz2024highresolution}. SERA-H and FORMS report no S1 ablation.

A comparison of fusion stages found early fusion the weakest on S2 and S1 imagery~\cite{hong2021more}. In S1 and S2
time series, it was the least robust to missing optical dates, whereas per-modality temporal encoders with auxiliary
losses and date dropout improved fusion~\cite{saintefaregarnot2022multimodal}. With few optical dates, fusion keeping
every S1 date beat early fusion~\cite{oforiampofo2021crop}, and without per-branch auxiliary classifiers a dual-branch
network fell to about the S2-only level~\cite{ienco2019combining}.

To our knowledge, three points remain open. No study has added a per-pass S1 temporal branch to a dense S2 %
time-series model trained on airborne LiDAR. The S1 ablations we found withhold radar inputs, and none retrains with
S1 from other locations to separate radar information from added capacity, as remove-and-retrain
does~\cite{hooker2019benchmark}. Season tests varied S1 alone~\cite{ge2023sentinel1}, S2
alone~\cite{pauls2025capturing}, or both together~\cite{bermudez2026integrated}; none varied only the radar season and
pass count with S2 held fixed.

\section{Study Sites and Data}\label{sec:data}

\begin{figure*}[t]
\centering
\includegraphics{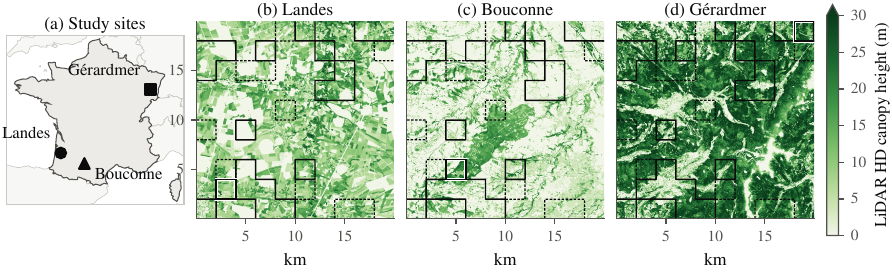}
\caption{Study sites. (a)~Location in France. (b)--(d)~LiDAR HD reference canopy height of each %
20~km~$\times$~20~km site (averaged to 20~m for display), with the 2~km test blocks (solid outlines) and validation
blocks (dashed). The other blocks are used for training, except a 500~m buffer around test and validation blocks. %
White squares: example blocks of Fig.~S1 in the supplementary material.}
\label{fig:sites}
\end{figure*}

\begin{table}[t]
\centering
\caption{Study sites and data. Cores are the $64\times64$-pixel (640~m) training/evaluation units; test pixels are LiDAR vegetation pixels (reference height $>0$) of the 2~km test blocks; vegetation share: their fraction of all test-block pixels.}
\label{tab:data}
\setlength{\tabcolsep}{2pt}
\footnotesize
\begin{tabular}{@{}>{\raggedright\arraybackslash}p{1.6cm}>{\raggedright\arraybackslash}p{2.27cm}>{\raggedright\arraybackslash}p{2.27cm}>{\raggedright\arraybackslash}p{2.27cm}@{}}
\toprule
 & Landes & Bouconne & G\'erardmer \\
\midrule
Center & 44.28\textdegree N, 0.80\textdegree W & 43.65\textdegree N, 1.24\textdegree E & 48.06\textdegree N, 6.94\textdegree E \\  %
Landscape & maritime-pine plantations & oak forest, farmland mosaic & mountain forest, mainly conifers \\  %
LiDAR HD flight & 24 Aug--9 Sep 2023 & 29 May--1 Jun 2022 & 7 Mar--22 Apr 2022 \\  %
S2 clear dates & 12 (7 Jul--10 Oct) & 12 (30 May--7 Oct) & 12 (16 Jun--19 Oct) \\  %
S1 RTC passes & 87 (3 orbits) & 120 (4 orbits) & 61 (2 orbits) \\  %
Cores (train/val/test) & 33,012/344/266 & 33,453/366/280 & 34,211/369/281 \\  %
Test vegetation pixels & 536,748 & 262,010 & 667,572 \\  %
Vegetation share (test) & 67\% & 33\% & 83\% \\  %
\bottomrule
\end{tabular}
\end{table}

\subsection{Study Sites}\label{sec:data-sites}
We used three 20~km~$\times$~20~km sites in France (Fig.~\ref{fig:sites}, Table~\ref{tab:data}). The Landes %
site lies in the near-continuous maritime-pine plantations of the Landes de Gascogne, where a GEDI-trained map used
an S2 composite~\cite{schwartz2024highresolution}. We use an S2 time series and airborne LiDAR labels instead. The Bouconne site, west of
Toulouse, holds one closed oak forest within a farmland mosaic, so the vegetation share of its test blocks is half
that of Landes. The G\'erardmer site, in the Vosges mountains, is a mainly coniferous forest with the largest %
vegetation share. We chose the three sites for their contrasts in forest type, fragmentation, and terrain. %

\subsection{Reference Canopy Heights}\label{sec:data-ref}
\begin{figure}[t]
\centering
\includegraphics{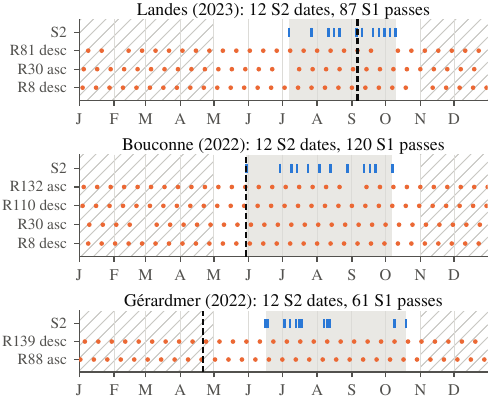}
\caption{Acquisitions of the LiDAR year: S2 clear dates (ticks) and S1 passes of each relative orbit (dots; asc,
desc: ascending, descending). Dashed: LiDAR reference date. Gray: span of the S2 dates (optical period). Hatched:
November--April.}
\label{fig:timeline}
\end{figure}

Reference heights came from the LiDAR HD program of the French mapping agency (IGN)~\cite{ign2025programme}: its 0.5~m canopy height model %
(MNH)~\cite{ign2026mnh} and its classification map. Following THREASURE-Net~\cite{kalinicheva2026superresolved}, a
0.5~m pixel counted as high vegetation if classified as vegetation with an MNH of at least 1.5~m. A 10~m cell took %
the 95th percentile (P95) of its high-vegetation pixels, or 0 when they covered less than 5\% of it. Inside the %
flight year's declared crop parcels (RPG)~\cite{ign2026rpg}, heights below 5~m were set to 0, and cells with less %
than 50\% LiDAR coverage were excluded. THREASURE-Net instead takes the P95 of the LiDAR returns. Cells with a %
reference height above 0 are vegetation pixels, the only ones scored. The temporal attention is queried with the
LiDAR reference date, 6~Sep 2023 at Landes, 30~May 2022 at Bouconne, and 21~Apr 2022 at G\'erardmer %
(Fig.~\ref{fig:timeline}). G\'erardmer was flown leaf-off, from 7~Mar to 22~Apr 2022, and its reference date falls 56~days before its %
first S2 date, so its deciduous stands carry leaf-off reference heights. %

\subsection{Sentinel-2 Time Series}\label{sec:data-s2}
We used Sen2Cor Level-2A reflectance~\cite{drusch2012sentinel2,mainknorn2017sen2cor} from the Microsoft Planetary %
Computer~\cite{microsoft2022planetarycomputer}, from May to October of the flight year as in THREASURE-Net, which
used MAJA products~\cite{hagolle2017maja}. Pixels in scene-classification classes 0, 1, 3, 8, 9, and 10 were masked. %
With THREASURE-Net's thresholds, dates with more than 50\% of the site masked or 10\% without data were dropped. %
The 12 clearest remaining dates were kept, each with 10 bands (B02--B08, B8A, B11, B12) at 10~m. Their span, the %
optical period, starts in July at Landes, where no May or June date was among the clearest. It starts on the %
LiDAR date at Bouconne and in mid-June at G\'erardmer. %
One Landes date (5~Sep 2023) looks hazy, with visible-band medians 2--3 times those of its neighbors, %
although the scene classification marks it clear.

\subsection{Sentinel-1 Time Series}\label{sec:data-s1}
For S1~\cite{torres2012gmes}, we used the Planetary Computer radiometrically terrain-corrected (RTC)
collection~\cite{microsoft2026sentinel1}: terrain-flattened $\gamma^0$~\cite{small2011flattening} in VV and VH at %
10~m over the whole flight year. A pass is one acquisition day on one relative orbit (Fig.~\ref{fig:timeline}).
Linear $\gamma^0$ was averaged into 20~m cells and converted to dB, and passes covering less than 30\% of the grid %
were dropped. All passes are from Sentinel-1A, as Sentinel-1B failed in December 2021~\cite{esa2022mission}, so each %
orbit was observed at most once per 12-day cycle~\cite{esa2026s1mission}. The collection carries no incidence angle. %
We did not correct offsets of 2--39~m between the S1 tracks and the LiDAR; at Landes, they grew with canopy height. %
At G\'erardmer, ascending and descending VV differed more over forest than at the flatter sites (standard deviation
2.0 against 0.8--1.6~dB), suggesting residual terrain effects. %

\subsection{Spatial Split and Samples}\label{sec:data-split}
As random splits of spatially dependent data underestimate prediction
error~\cite{roberts2017crossvalidation,ploton2020spatial}, we divided each site into 2~km blocks. We drew 20\% of them for %
test and 10\% for validation (20 test blocks per site). Training pixels within 500~m of these blocks were excluded. %
As in THREASURE-Net, samples were $64\times64$-pixel cores (640~m) with a 24-pixel input margin. Training cores were %
taken on an 8-pixel stride when at least 25\% of their pixels were training pixels and 2\% training vegetation; %
only training pixels entered the loss. Validation cores used a 32-pixel stride and at least 50\% validation pixels, %
and test cores tiled the grid where they contained test vegetation pixels (Table~\ref{tab:data}). %

\section{Method}\label{sec:method}

Given up to 12 clear S2 dates and the S1 passes of the LiDAR year, the model predicts the reference height $Y$ of each %
10~m pixel. We kept THREASURE-Net~\cite{kalinicheva2026superresolved} as an S2 trunk and added an S1 branch that %
joins it through a gated residual, which gives SCION (Fig.~\ref{fig:arch}; simplified view and example window in Figs.~S2 and~S3 of the
supplementary material). Each sensor thus has its own temporal encoder, which is
late fusion in the terms of~\cite{saintefaregarnot2022multimodal}. Every component follows a published design; what
we evaluate is their transfer to LiDAR-supervised height regression.

\begin{figure*}[t]
\centering
\includegraphics{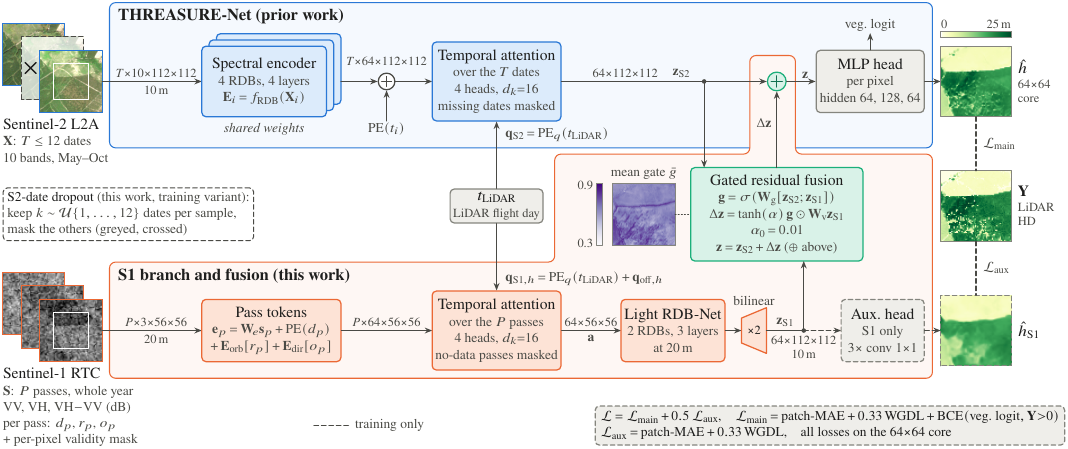}
\caption{Architecture of SCION, shown on one Landes test window (real inputs and outputs of the date-dropout model, seed~0, %
all 12 dates, 640~m core). Top: THREASURE-Net~\cite{kalinicheva2026superresolved}, a residual-dense-block encoder
shared across the $T\le12$ Sentinel-2 dates and a per-pixel temporal attention queried by the LiDAR acquisition day %
$t_{\mathrm{LiDAR}}$, gives $\mathbf{z}_{\mathrm{S2}}$. Bottom (this work): every Sentinel-1 pass of the LiDAR year
becomes a token per 20~m pixel. An attention of the same design pools the valid passes, and the result is refined at %
20~m and upsampled to $\mathbf{z}_{\mathrm{S1}}$ at 10~m. The gated residual $\Delta\mathbf{z}$ is added to
$\mathbf{z}_{\mathrm{S2}}$ before the head; an auxiliary head predicts $\hat{h}_{\mathrm{S1}}$ from
$\mathbf{z}_{\mathrm{S1}}$ alone. Dashed parts serve training only. Sizes read (dates or passes~$\times$)
channels~$\times$ rows~$\times$ columns.}
\label{fig:arch}
\end{figure*}

\subsection{Sentinel-2 Trunk}\label{sec:method-trunk}
We used the released modules of THREASURE-Net unchanged, in the 10~m variant without pixel-shuffle upsampling. Each %
date $\mathbf{X}_i$ ($T\le12$) of 10 bands was encoded by a residual-dense-block (RDB) network~\cite{zhang2018residual} %
shared across dates. The original model also takes a cloud mask and sun and view angles. The sinusoidal %
encoding~\cite{vaswani2017attention} of the day of year was added, and a per-pixel temporal attention derived from the lightweight temporal
attention encoder (L-TAE)~\cite{saintefaregarnot2020lightweight} merged the dates into $\mathbf{z}_{\mathrm{S2}}$. Its query, %
$\mathbf{q}_{\mathrm{S2}}=\mathrm{PE}_q(t_{\mathrm{LiDAR}})$, encodes the LiDAR acquisition day and ties the prediction
to the date of the reference heights. In the released code, $\mathrm{PE}_q$ is a fixed sinusoid. A per-pixel multilayer perceptron %
mapped $\mathbf{z}_{\mathrm{S2}}$ to the height $\hat{h}$ and a vegetation logit $\hat{\ell}$. Losses and predictions
used the central $64\times64$-pixel core (640~m) of each $112\times112$-pixel input window. Heights were standardized %
as $y=(Y-11.3~\mathrm{m})/13.85~\mathrm{m}$, and predictions were clipped at 0~m. The loss was %
\begin{gather}
\mathcal{L}_{\mathrm{MAE}}(\hat{h})=\frac{1}{B}\sum_{b=1}^{B}\frac{\sum_{j}w_{bj}\,\lvert\hat{h}_{bj}-y_{bj}\rvert}{\sum_{j}w_{bj}},\label{eq:mae}\\
\mathcal{L}_{\mathrm{main}}=\mathcal{L}_{\mathrm{MAE}}(\hat{h})+0.33\,\mathcal{L}_{\mathrm{WGDL}}(\hat{h})+\mathcal{L}_{\mathrm{BCE}}(\hat{\ell}),\label{eq:main} %
\end{gather}
where $b$ indexes the $B$ windows of a batch and $j$ the core pixels. The weight $w_{bj}$ is 1 on vegetation pixels %
($Y>0$) of the training blocks, 0.1 on their other pixels and 0 elsewhere. $\mathcal{L}_{\mathrm{WGDL}}$ penalizes
differences between the spatial gradients of $\hat{h}$ and $y$ (weighted gradient-difference loss~\cite{mathieu2016deep}), with more weight where the
target gradient is large. The term $\mathcal{L}_{\mathrm{BCE}}$ is the binary cross-entropy between $\hat{\ell}$ and $[Y>0]$ %
where $w>0$.

\subsection{Sentinel-1 Branch}\label{sec:method-branch}
The branch keeps every pass at its own date, instead of a composite or of radar matched to the S2 dates, so that any
season can contribute. Pass $p$ of the $P$ passes of the LiDAR year (Table~\ref{tab:data}) has a day of year $d_p$, a
relative orbit $r_p$, and an orbit direction $o_p$. At each 20~m pixel, its features $\mathbf{s}_p$ are VV, VH, and VH$-$VV %
in dB, standardized with training-pixel statistics. Its token is
\begin{equation}
\mathbf{e}_p=\mathbf{W}_e\mathbf{s}_p+\mathrm{PE}(d_p)+\mathbf{E}_{\mathrm{orb}}[r_p]+\mathbf{E}_{\mathrm{dir}}[o_p],
\label{eq:token}
\end{equation}
where $\mathbf{W}_e$ is a learned affine map to 64 channels, PE the date encoding of the trunk, and %
$\mathbf{E}_{\mathrm{orb}}$ and $\mathbf{E}_{\mathrm{dir}}$ learned embeddings. They stand in for the incidence angle,
absent from the RTC items. An attention of the trunk's design, with its own weights, pooled the tokens per pixel:
\begin{equation}
\begin{aligned}
\mathbf{a}_h&=\sum_{p\in\mathcal{V}}\frac{\exp\beta_{p,h}}{\sum_{p'\in\mathcal{V}}\exp\beta_{p',h}}\,\mathbf{e}_{p,h},\\
\beta_{p,h}&=\mathbf{q}_{\mathrm{S1},h}^{\top}\mathbf{W}_{k,h}\,\mathbf{e}_p/\sqrt{d_k},\\
\mathbf{q}_{\mathrm{S1},h}&=\mathrm{PE}_q(t_{\mathrm{LiDAR}})+\mathbf{q}_{\mathrm{off},h},
\end{aligned}
\label{eq:pool}
\end{equation}
where $\mathcal{V}$ is the set of passes with data at the pixel, $h\in\{1,\dots,4\}$ the head, $\mathbf{W}_{k,h}$ its %
key projection, $\mathbf{e}_{p,h}$ the $h$th 16-channel group of $\mathbf{e}_p$, and $d_k=16$. The learned offset
$\mathbf{q}_{\mathrm{off},h}$ makes the query L-TAE-like~\cite{saintefaregarnot2020lightweight}.
The output $\mathbf{a}=[\mathbf{a}_1;\dots;\mathbf{a}_4]$ is $\mathbf{0}$ where $\mathcal{V}$ is empty, which handles %
orbits that cover only part of a window. A light RDB network refined $\mathbf{a}$ at 20~m, and bilinear upsampling
gave $\mathbf{z}_{\mathrm{S1}}$ at 10~m. %

\subsection{Gated Residual Fusion}\label{sec:method-fusion}
The radar features entered the trunk after its temporal attention, before the head:
\begin{equation}
\begin{aligned}
\mathbf{z}&=\mathbf{z}_{\mathrm{S2}}+\Delta\mathbf{z},\qquad
\Delta\mathbf{z}=\tanh(\alpha)\,\mathbf{g}\odot\mathbf{W}_{\mathrm{v}}\mathbf{z}_{\mathrm{S1}},\\
\mathbf{g}&=\sigma\big(\mathbf{W}_{\mathrm{g}}[\mathbf{z}_{\mathrm{S2}};\mathbf{z}_{\mathrm{S1}}]\big),
\end{aligned}
\label{eq:fusion}
\end{equation}
where $[\cdot\,;\cdot]$ concatenates channels, $\mathbf{W}_{\mathrm{g}}$ and $\mathbf{W}_{\mathrm{v}}$ are $1\times1$ %
convolutions, $\sigma$ is the sigmoid, $\odot$ the element-wise product, and $\alpha$ a learned scalar initialized at
$\alpha_0=0.01$. The gate $\mathbf{g}$, computed per pixel and channel from both modalities, sets how much radar each
feature receives, as in the gated multimodal unit~\cite{arevalo2020gated}. With $\tanh(\alpha_0)\approx0.01$, the %
SCION starts almost as the S2-only model, as in ReZero~\cite{bachlechner2021rezero} and
Flamingo~\cite{alayrac2022flamingo}. Here, trunk and branch were trained jointly from scratch, and a nonzero
$\alpha_0$ gives the branch a gradient from the outset.

\subsection{Auxiliary S1-Only Head and Total Loss}\label{sec:method-aux}
To give the branch a direct training signal, an auxiliary head (three $1\times1$ convolutions with ReLU) predicted
$\hat{h}_{\mathrm{S1}}$ from $\mathbf{z}_{\mathrm{S1}}$ alone. Deep supervision~\cite{lee2015deeplysupervised}
and classifiers of S1 and S2 time series~\cite{ienco2019combining,saintefaregarnot2022multimodal} do the same. The total loss %
was
\begin{equation}
\begin{aligned}
\mathcal{L}&=\mathcal{L}_{\mathrm{main}}+0.5\,\mathcal{L}_{\mathrm{aux}},\\ %
\mathcal{L}_{\mathrm{aux}}&=\mathcal{L}_{\mathrm{MAE}}(\hat{h}_{\mathrm{S1}})+0.33\,\mathcal{L}_{\mathrm{WGDL}}(\hat{h}_{\mathrm{S1}}). %
\end{aligned}
\label{eq:loss}
\end{equation}
The auxiliary head does not enter $\hat{h}$; at test time it gives the S1-only error of Section~\ref{sec:results-util}.

\subsection{Training With Missing Dates}\label{sec:method-dropout}
The S2-only model and SCION were trained without date dropout (all 12 dates in every sample) and with it. With %
dropout, each sample kept $k\sim\mathcal{U}\{1,\dots,12\}$ of its dates, drawn without replacement, and the trunk's pad mask %
removed the others from the encoder and the attention. S1 passes were never dropped. This date-level analogue of
ModDrop~\cite{neverova2016moddrop} covered every series length down to one date.

\subsection{Implementation Details}\label{sec:method-impl}
All models were trained in PyTorch~\cite{paszke2019pytorch} from random initialization with one schedule: %
AdamW (learning rate $10^{-3}$, weight decay $10^{-4}$), a 300-step warm-up, and cosine
decay to zero at step 8000. Each batch held 4 windows with random $90^\circ$ rotations and flips; training used bfloat16 autocast and %
gradient clipping at 1. Every 500 steps, the validation MAE was computed with all 12 dates, and the best checkpoint %
was kept for testing. The S2-only model, SCION, and early fusion have 0.508, 0.737, and 0.510~M parameters. On one %
laptop GPU (NVIDIA RTX 2000 Ada, 8~GB), a run without date dropout took 63--73~min and 4.0--4.4~GB of memory. %

\section{Experimental Protocol}\label{sec:protocol}

\subsection{Compared Models}\label{sec:protocol-models}
At each site, the S2-only model and SCION were trained with and without date dropout (three seeds each), as in %
Section~\ref{sec:method}. Early fusion was trained with date dropout (seed~0) and the shuffled-S1 control without it %
(three seeds at Landes and G\'erardmer, one at Bouconne). The clear-sky comparison pairs the models trained without date dropout and tests S1 on a
full optical series at $k=12$, their training condition. The insurance comparison pairs those trained with it and %
asks how much S1 offsets missing clear dates at each $k$. The shuffled-S1 control is SCION trained on the
S1 of random other training cores (realistic statistics, no co-location) and evaluated with matched S1. Against
SCION and the S2-only model, it separates radar information from added capacity. It adapts
remove-and-retrain~\cite{hooker2019benchmark}: retraining measures the information in matched radar, whereas
test-time permutation (Section~\ref{sec:protocol-util}) measures reliance on it~\cite{gat2021perceptual}. Early
fusion, the common alternative route~\cite{saintefaregarnot2022multimodal,oforiampofo2021crop}, adds the median VV and
VH of the passes within 6~days of each S2 date as extra bands of that date. These bands stay when the date is dropped. %

\subsection{Evaluation by Number of Clear Dates}\label{sec:protocol-eval}
We scored the vegetation pixels of the 20 test blocks, giving each model $k\in\{12,6,3,2,1\}$ clear dates through %
10 fixed date subsets per $k<12$, identical for all models. A run's MAE at $k$ averages its subsets. MAE is the %
primary metric; at $k=12$ we also report the root-mean-square error (RMSE), bias (prediction minus reference), $R^2$, and MAE by height class and
test block.

\subsection{Statistics}\label{sec:protocol-stats}
Gains were averaged over same-seed pairs, in which the S2-only model and SCION shared initial trunk weights and %
training samples. Their 95\% percentile intervals came from 2000 bootstrap draws resampling seeds (keeping the %
pairing) and whole test blocks as clusters~\cite{field2007bootstrapping}, since neighboring
pixels are autocorrelated~\cite{ploton2020spatial}. One-seed intervals resample blocks only (\dag{} in
Table~\ref{tab:main}).

\subsection{Decision Rule Fixed in Advance}\label{sec:protocol-rule}
Before any result, in the spirit of preregistration~\cite{nosek2018preregistration}, we fixed a decision rule in %
time-stamped project notes; the released code implements it. With three seeds per model, it returned GO %
(pursue fusion) only if three criteria held: (i)~the insurance comparison showed a gain of at least 0.1~m at some $k\le3$ with a 95\% interval %
excluding zero; (ii)~its upper interval bound at $k=12$ was at least 0; and (iii)~S1 permutation raised the MAE by at least 0.05~m at $k=3$ or %
$1$.

\subsection{Reliance on S1}\label{sec:protocol-util}
Reliance on S1 is the MAE increase when each test core receives another test core's S1 (a fixed derangement) or the %
S1 training mean.

\subsection{Radar Season and Pass-Count Test}\label{sec:protocol-season}
To separate radar season (Fig.~\ref{fig:timeline}) from pass count, we retrained SCION without date
dropout on three S1 subsets. The first holds the optical-period passes (23 at Landes, 42 at Bouconne, 21 at G\'erardmer). The other two hold November--April or %
year-round passes of the flight year, with as many passes per relative orbit as the first, evenly %
spaced in date order. Training, validation, test, and S1 standardization used only these passes. The interpretation
rule, fixed before any result, reads at $k=12$ %
\begin{equation}
R=\frac{G_{\mathrm{win}}}{G_{\mathrm{full}}},\qquad
R'=1-\frac{M_{\mathrm{win}}-M_{\mathrm{full}}}{\bar{G}_{\mathrm{full}}}, %
\label{eq:share}
\end{equation}
where $G_{\mathrm{win}}$ and $G_{\mathrm{full}}$ are the gains over the S2-only model with optical-period and with all
passes, on the seeds run with the former; $M_{\mathrm{win}}$ and $M_{\mathrm{full}}$ the corresponding MAEs averaged
over all their seeds; and $\bar{G}_{\mathrm{full}}$ the three-seed full-year gain. A value $R\ge0.67$ attributes most %
of the gain to optical-period radar, $R<0.33$ mostly to the other passes, and values in between to both. At Landes, whose S2-only MAE varies
across seeds, a reading stands only if $R'$ agrees with $R$. At Bouconne, with its small gain, $R$ is read only if
$|G_{\mathrm{win}}-G_{\mathrm{full}}|>0.05$~m; otherwise, no season effect is detectable. One-seed subset differences %
below 0.05~m count as none. All subsets have seed~0, and the optical-period one also has seeds 1 and 2 at Landes %
and Bouconne (Fig.~\ref{fig:season}). Bouconne's November--April and year-round runs, added after its seed-0
optical-period result, are exploratory. %
At G\'erardmer, only the optical-period subset was run (seed~0), after the main results, so its reading is also %
exploratory.

\section{Results}\label{sec:results}

Errors are test MAE on the vegetation pixels of the 20 test blocks per site. Each gain (positive when the second %
model is better) is followed by its 95\% bootstrap interval, block-only when one seed exists. %

\begin{table*}[t]
\centering
\caption{Test MAE (m) on vegetation pixels with $k$ clear Sentinel-2 dates (mean over seeds; the number of seeds is in brackets), and gains (m; positive = second model better) with 95\% block$\times$seed bootstrap intervals. Models without date dropout were trained with all 12 dates, so $k<12$ is outside their training conditions. Gains compare models trained alike: the clear-sky, matched-versus-shuffled and shuffled-versus-S2-only rows without date dropout, the other rows with it. \dag: one seed, the interval resamples test blocks only.}
\label{tab:main}
\setlength{\tabcolsep}{3pt}
\footnotesize
\begin{tabular}{@{}lccccccccc@{}}
\toprule
 & \multicolumn{3}{c}{Landes} & \multicolumn{3}{c}{Bouconne} & \multicolumn{3}{c}{G\'erardmer} \\
\cmidrule(lr){2-4}\cmidrule(lr){5-7}\cmidrule(lr){8-10}
Model & $k=12$ & $k=3$ & $k=1$ & $k=12$ & $k=3$ & $k=1$ & $k=12$ & $k=3$ & $k=1$ \\
\midrule
\multicolumn{10}{@{}l}{\emph{Without date dropout}} \\
S2 only & 1.79$^{[3]}$ & 2.10 & 3.80 & 2.33$^{[3]}$ & 2.74 & 3.86 & 3.15$^{[3]}$ & 4.53 & 6.87 \\  %
SCION (ours) & 1.52$^{[3]}$ & 1.75 & 2.80 & 2.22$^{[3]}$ & 2.61 & 3.70 & 3.03$^{[3]}$ & 4.12 & 5.70 \\  %
SCION, shuffled S1 & 1.84$^{[3]}$ & 2.19 & 3.80 & 2.45$^{[1]}$ & 2.79 & 3.97 & 3.16$^{[3]}$ & 4.22 & 6.80 \\  %
\addlinespace[2pt]
\multicolumn{10}{@{}l}{\emph{With date dropout}} \\
S2 only & 1.89$^{[3]}$ & 2.10 & 2.51 & 2.43$^{[3]}$ & 2.75 & 3.34 & 3.34$^{[3]}$ & 3.60 & 4.27 \\  %
SCION (ours) & 1.59$^{[3]}$ & 1.68 & 1.93 & 2.32$^{[3]}$ & 2.57 & 3.01 & 3.17$^{[3]}$ & 3.42 & 3.98 \\  %
Early fusion (S1 as extra bands) & 1.86$^{[1]}$ & 2.04 & 2.46 & 2.55$^{[1]}$ & 2.82 & 3.31 & 3.35$^{[1]}$ & 3.60 & 4.24 \\  %
\midrule
\multicolumn{10}{@{}l}{\emph{Gains}} \\
SCION vs S2 only, clear sky & +0.27 & +0.34 & +1.00 & +0.11 & +0.13 & +0.16 & +0.12 & +0.41 & +1.17 \\  %
SCION vs S2 only, insurance & +0.31 & +0.42 & +0.58 & +0.11 & +0.17 & +0.33 & +0.18 & +0.18 & +0.29 \\  %
Matched vs shuffled S1 & +0.33 & +0.44 & +1.01 & +0.21\dag & +0.22\dag & +0.27\dag & +0.13 & +0.10 & +1.10 \\  %
Shuffled S1 vs S2 only & $-$0.06 & $-$0.10 & $-$0.01 & $-$0.11\dag & $-$0.05\dag & $-$0.12\dag & $-$0.01 & +0.31 & +0.07 \\  %
Early fusion vs S2 only & +0.08\dag & +0.10\dag & +0.07\dag & $-$0.09\dag & $-$0.04\dag & +0.06\dag & $-$0.07\dag & $-$0.04\dag & +0.04\dag \\  %
SCION vs early fusion & +0.26\dag & +0.35\dag & +0.52\dag & +0.23\dag & +0.23\dag & +0.29\dag & +0.15\dag & +0.16\dag & +0.24\dag \\  %
\midrule
\multicolumn{10}{@{}l}{\emph{95\% intervals of the two main gains}} \\
SCION vs S2 only, clear sky & {\scriptsize[0.22, 0.34]} & {\scriptsize[0.30, 0.39]} & {\scriptsize[0.72, 1.25]} & {\scriptsize[0.05, 0.19]} & {\scriptsize[0.02, 0.24]} & {\scriptsize[$-$0.05, 0.38]} & {\scriptsize[0.05, 0.20]} & {\scriptsize[$-$0.18, 0.80]} & {\scriptsize[0.71, 1.58]} \\  %
SCION vs S2 only, insurance & {\scriptsize[0.22, 0.39]} & {\scriptsize[0.32, 0.51]} & {\scriptsize[0.52, 0.66]} & {\scriptsize[0.04, 0.17]} & {\scriptsize[0.09, 0.25]} & {\scriptsize[0.19, 0.46]} & {\scriptsize[0.09, 0.29]} & {\scriptsize[0.11, 0.27]} & {\scriptsize[0.22, 0.36]} \\  %
\bottomrule
\end{tabular}
\end{table*}

\subsection{Radar Improves Accuracy at All Three Sites}\label{sec:results-gain}

In the clear-sky comparison ($k=12$, no date dropout), SCION lowered the MAE from 1.79 to 1.52~m at Landes, %
a gain of 0.272~m [0.216, 0.336] or 15\%. %
At Bouconne, the MAE fell from 2.33 to 2.22~m, a gain of 0.110~m [0.047, 0.187] or 4.7\% (Table~\ref{tab:main}). %
At G\'erardmer, it fell from 3.15 to 3.03~m, a gain of 0.117~m [0.051, 0.199] or 3.7\%. %
Every seed improved, by 0.225--0.331~m at Landes, 0.104--0.121~m at Bouconne, and 0.062--0.203~m at G\'erardmer. %
RMSE fell from 2.55, 3.14, and 4.17~m to 2.23, 2.99, and 4.04~m, and $R^2$ rose from 0.814, 0.763, and 0.741 to %
0.858, 0.785, and 0.757. The bias shrank from $-0.59$, $-0.66$, and $-0.44$~m to $-0.38$, $-0.62$, and $-0.07$~m. %

\begin{figure}[t]
\centering
\includegraphics{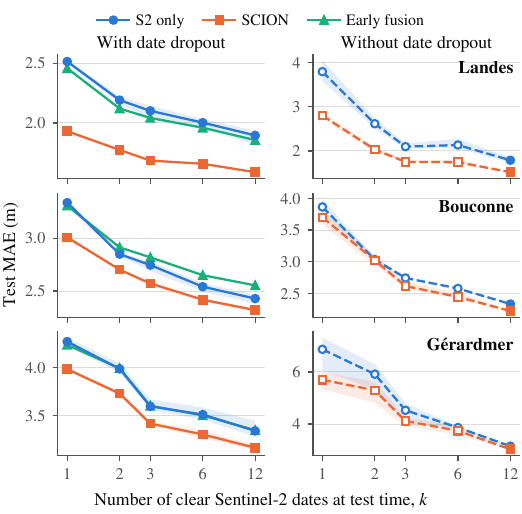}
\caption{Test MAE against the number $k$ of clear S2 dates given at test time, for models trained with (left) and %
without (right, dashed) date dropout; each panel has its own y-scale. Lines: mean over three seeds (early fusion:
seed~0); bands: range over seeds. Open markers: $k<12$ without date dropout, outside the training conditions. Each
value for $k<12$ averages 10 fixed date subsets shared by all models.} %
\label{fig:kcurve}
\end{figure}

One of the two SCION variants had the lowest MAE at every $k$ (Fig.~\ref{fig:kcurve}). As the no-dropout models degraded fast below %
three dates, outside their training conditions, small $k$ is compared through the insurance comparison. Its gain %
grew as clear dates became scarce: from 0.308~m [0.222, 0.391] at $k=12$ to 0.584~m [0.519, 0.659] at $k=1$ at Landes %
(16\% to 23\%). At Bouconne, it grew from 0.109~m [0.045, 0.171] to 0.328~m [0.187, 0.459] (4.5\% to 9.8\%). %
At G\'erardmer, it rose from 0.176~m [0.086, 0.287] to 0.287~m [0.216, 0.364] (5.3\% to 6.7\%). %
All three criteria of the decision rule fixed in advance held at all three sites (verdict GO). %
With one clear date, SCION with date dropout reached 1.93~m at Landes, close to the S2-only models given all 12 dates %
(1.79 and 1.89~m). At Bouconne and G\'erardmer, it reached 3.01 and 3.98~m, against 2.33 and 3.15~m. %
The S2-only reference was strong: our reproduction of
THREASURE-Net~\cite{kalinicheva2026superresolved} with 4000 training steps scored 2.656~m at Bouconne under the same %
evaluation, 0.33~m worse than our 8000-step S2-only model. %

\subsection{The Gain Requires Location-Matched Radar}\label{sec:results-control}

\begin{figure*}[t]
\centering
\includegraphics{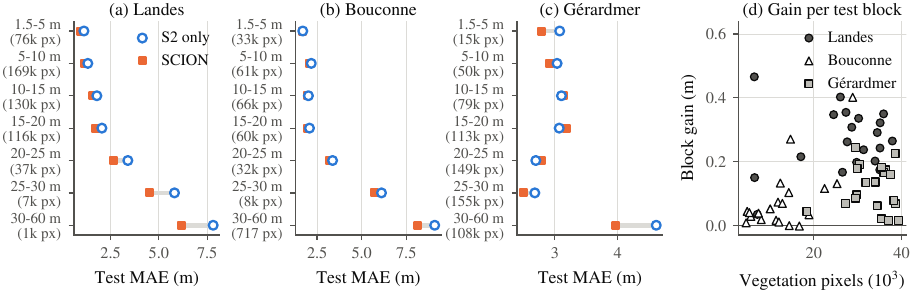}
\caption{Where the gain occurs (no date dropout, $k=12$, mean over three seeds). (a)--(c)~Test MAE of the S2-only model and %
SCION per LiDAR height class, with the number of test pixels. (d)~Gain of SCION in each 2~km test
block against the block's number of vegetation test pixels (20 blocks per site).} %
\label{fig:classes}
\end{figure*}

The shuffled-S1 control, retrained with the radar of random other training cores, was no better than the S2-only
model. Its gains were $-0.056$~m [$-0.085$, $-0.032$] at Landes, $-0.108$~m [$-0.149$, $-0.070$] at Bouconne (one seed), and %
$-0.011$~m [$-0.053$, 0.029] at G\'erardmer. Matched radar beat it by 0.327~m [0.276, 0.383], 0.212~m [0.130, 0.292], %
and 0.129~m [0.055, 0.211]. The control learned to ignore its radar: permuting it at test time changed its MAE %
by less than 0.01~m. The added branch, parameters, and auxiliary loss thus did not lower the error without %
location-matched radar.

SCION also beat early fusion, by 0.26~m at Landes, 0.23~m at Bouconne, and 0.15~m at G\'erardmer %
($k=12$, seed~0, both with date dropout). Early fusion, however, saw only radar acquired within 6~days of each S2 date %
(Section~\ref{sec:protocol-models}), so this comparison mixes the fusion route with radar coverage. Its own gain %
over S2 only ($+0.081$, $-0.086$, and $-0.066$~m) is at the level of seed noise, so we do not interpret its sign. %

\subsection{How Much SCION Uses S1}\label{sec:results-util}

Giving each test patch the radar of another patch raised the MAE of SCION without date dropout by 2.24, 0.88, %
and 0.92~m at Landes, Bouconne, and G\'erardmer. Replacing the radar by its training mean raised it by 1.26, 0.45, %
and 1.23~m. SCION with date dropout relied on S1 more (2.94, 1.96, and 1.29~m), early fusion much less %
(0.76, 0.05, and 0.23~m). The mean gate stayed between 0.52 and 0.65, and $\tanh\alpha$ grew from 0.01 to %
0.12--0.16. The S1-only auxiliary head of the no-dropout model reached 2.28~m at Landes, 1.28 times the S2-only %
error. At Bouconne and G\'erardmer, it reached 4.12 and 5.07~m, 1.77 and 1.61 times. %

\subsection{Where the Gain Occurs}\label{sec:results-where}

At all three sites, the gain was largest in the tallest class (Fig.~\ref{fig:classes}(a)--(c)). At Landes, the class
MAE fell from 1.13 to 0.95~m between 1.5 and 5~m and from 7.81 to 6.16~m above 30~m. At Bouconne, the gain was %
0.04~m in the lowest class and 0.94~m above 30~m, a class of only 717 pixels. At G\'erardmer, the class MAE fell %
from 3.08 to 2.79~m between 1.5 and 5~m and from 4.62 to 3.97~m above 30~m. It rose by up to 0.12~m between %
10 and 25~m. Across blocks (Fig.~\ref{fig:classes}(d)), the gain was widespread at Landes and G\'erardmer, where %
all 20 blocks improved (medians 0.26 and 0.12~m). It was concentrated at Bouconne, where 18 of 20 improved (median %
0.04~m) and block 72, the forest block with the most vegetation, gave 40\% of the gain. Block gain correlated %
with vegetation pixels at Bouconne (Pearson $r=0.63$) but weakly at Landes ($r=0.16$) and not at G\'erardmer ($r=0.02$). In the %
example blocks of Fig.~S1 (supplementary material; chosen for their large gain), the seed-0 MAE fell from 1.56 to %
1.18~m, from 3.33 to 3.01~m, and from 3.37 to 2.94~m. With one %
clear date, SCION with date dropout beat S2 only at Bouconne on each of the 10 single dates tested, by 0.07 to %
0.80~m, most where S2 alone was worst. %

\begin{figure}[t]
\centering
\includegraphics{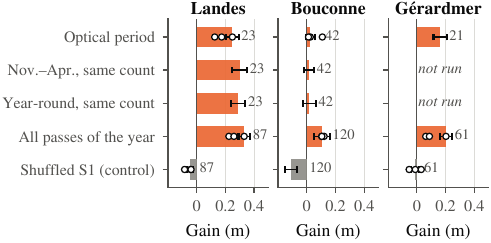}
\caption{Gain over S2 only ($k=12$) of SCION without date dropout, trained and tested with a subset of the %
S1 passes: optical period (span of the 12 S2 dates), Nov.--Apr., or year-round, the last two with as many passes per
orbit as the first. Bars: seed~0, with block-bootstrap 95\% intervals; dots: individual seeds; numbers: passes;
gray: shuffled-S1 control. At G\'erardmer, only the optical-period subset was run.}
\label{fig:season}
\end{figure}

\subsection{Which Radar Acquisitions Carry the Gain}\label{sec:results-season}

At Landes, radar from the optical period alone kept about two thirds of the gain (Fig.~\ref{fig:season}). Over three %
seeds, the optical-period model gained 0.183~m [0.123, 0.250] over S2 only, and the other passes added %
0.089~m [0.063, 0.118]. Thus $R$ and $R'$ both equal 0.674, which reaches the rule's threshold of 0.67, but only just. With %
seed~0 alone, $R$ was 0.75; the year-round and Nov.--Apr.\ subsets of equal size kept 0.87 and 0.90. Nov.--Apr.\ %
radar beat optical-period radar by 0.050~m [0.024, 0.083], exactly at the rule's 0.05~m one-seed threshold; %
the other differences between subsets, 0.013 to 0.044~m, fell below it. In %
an exploratory reading outside the rule, at $k=1$ the year-round subset gave 2.868~m against 3.112~m for %
Nov.--Apr., 3.415~m for the optical period, and 2.789~m for all passes (seed~0).

At Bouconne, the optical-period model gained 0.025, 0.109, and 0.012~m at seeds 0--2, against 0.104, 0.121, and %
0.105~m for all passes. Over three seeds, it gained 0.048~m [0.002, 0.137], and the other passes added 0.062~m %
[0.016, 0.119]. As this difference exceeds the rule's 0.05~m guard, $R=0.44$ is read: both sources carry part of %
the gain. With seeds 0 and 1 only, the difference had been 0.046~m, below the guard. In exploratory seed-0 runs, %
42 passes from November to April or across the year gained 0.013 and 0.015~m, like the optical period. %

At G\'erardmer (seed~0, exploratory), the 21 optical-period passes, none within the leaf-off LiDAR flight window, %
gained 0.158~m [0.113, 0.207] over S2 only. All passes gained 0.203~m, so $R=0.78$ ($R'=0.94$), and the other %
passes added 0.045~m [0.024, 0.066]. %

\section{Discussion}\label{sec:discussion}

\subsection{Why the Gain Depends on the Site}\label{sec:discussion-site}

Since the shuffled-S1 control excluded added capacity at all three sites (one seed at Bouconne), the site contrast %
concerns what matched radar adds to S2. Radar on its own carried far more height information at Landes, where the
S1-only head erred 1.28 times as much as the S2-only model. The ratio was 1.77 at Bouconne and 1.61 at %
G\'erardmer (Section~\ref{sec:results-util}). This fits the C-band behavior recalled in Section~\ref{sec:related-sar}. Over
Landes pine, cross-polarized backscatter was the most biomass-sensitive channel~\cite{letoan1992relating}. Over
temperate deciduous forest, it follows phenology~\cite{frison2018potential,ruetschi2018using}, which
dense S2 series already record~\cite{kalinicheva2026superresolved}. The ratio does not order the two other sites,
however: G\'erardmer had the smallest relative gain. %

Vegetation also covers twice as large a share of the test blocks at Landes as at Bouconne (Table~\ref{tab:data}). At %
Bouconne, the gain grew with the vegetation of the blocks (Fig.~\ref{fig:classes}(d)). Its forest block with the %
most vegetation gained 0.40~m, 12\% of its S2-only error, close to the 15\% at Landes. Yet G\'erardmer, the most %
forested site, gained only 3.7\%, and its block gains did not follow vegetation. The forest share alone thus does %
not explain the contrast. At all three sites, the gain was largest in the tallest class,
where S2-only errors peak and where the THREASURE-Net authors expected radar to
help~\cite{kalinicheva2026superresolved}. Since S1-only heights saturated above 25--30~m in a deciduous %
forest~\cite{bruggisser2021potential}, radar seems to complement the optical series there rather than measure height
on its own. With three sites, landscape, forest type, terrain, and radar signal strength still vary together, so no %
mechanism is established.

At G\'erardmer, matched radar beat shuffled radar although in-forest backscatter barely followed height: the %
Spearman correlation of P95 height with annual mean VH was 0.013, against 0.758 at Landes. Ascending and descending views also differed most %
there (Section~\ref{sec:data-s1}), so the radar may carry residual terrain as well as canopy information. Without %
a terrain-only baseline, we do not attribute this gain to C-band height sensitivity. %

\subsection{What the Season Test Shows}\label{sec:discussion-season}

At Landes, the gain is not a season artifact. Radar acquired during the optical period kept about two thirds of it, %
so S1 supplied information missing from the S2 series rather than only
the months S2 never saw. Conversely, Nov.--Apr.\ radar did at least as well as optical-period radar (seed~0), so %
this information is not tied to the summer. Whether the remaining third comes from the spread or the number of the other passes is
unresolved. The exploratory $k=1$ reading suggests that spread matters when clear dates are scarce. %
At Bouconne, optical-period radar kept less than half of a smaller gain, and its share varied strongly across seeds. %
The passes outside the optical period differ from it in both months and number (120 against 42). At seed~0, 42 %
passes gave similar small gains in any season, which points to pass count rather than season, but on one seed only. %
At G\'erardmer, optical-period radar kept about four fifths of the gain (seed~0, exploratory), so most of the gain did not %
depend on the passes of its leaf-off flight window.
As deciduous and coniferous stands follow opposite seasonal cycles in
VH~\cite{ruetschi2018using}, a leaf-off effect could be expected over the oaks, but our test neither confirms nor
excludes it. If pass count matters, for instance through multitemporal speckle reduction~\cite{quegan2001filtering},
the six-day repeat of the restored two-satellite constellation~\cite{esa2026s1mission} could raise the gain. %

\subsection{Implications for National Mapping}\label{sec:discussion-practice}

For annual national maps such as those of THREASURE-Net~\cite{kalinicheva2026superresolved}, S1 offers insurance
against cloud cover: with date dropout, the gain grew as clear dates became scarce. THREASURE-Net discards series with %
fewer than five dates, whereas SCION with date dropout still beat S2 alone with one date. Our subsets, however, removed %
dates at random, while real gaps cluster: Landes had no May or June date among its 12 clearest. The fusion route %
also matters. Keeping every pass in its own branch beat stacking date-matched S1 as extra bands, in line with
comparisons of fusion stages~\cite{hong2021more,saintefaregarnot2022multimodal}, although early fusion also saw
less radar. Starting near the S2-only model, the branch could also be grafted onto a trained national model (not
tested here). It is light (0.23~M parameters, about 0.06~s per 0.44~s training step). SCION, however, came to depend %
on radar: replacing it by its training mean cost several times the gain. Production would therefore need complete %
radar inputs or S1 modality dropout~\cite{neverova2016moddrop}.

\subsection{Limitations and Future Work}\label{sec:discussion-limits}

Our evidence comes from three 20~km~$\times$~20~km sites, one year each, with one model per site. It does not show %
that the gain transfers to other forests, years, or a pooled national model. The G\'erardmer LiDAR was flown
leaf-off before its S2 dates, and we could not measure the resulting bias for its deciduous stands. %
The setup also departs from THREASURE-Net:
Sen2Cor instead of MAJA inputs~\cite{hagolle2017maja}, a P95 over canopy-height-model pixels instead of LiDAR %
returns, 10~m output, and S1 from one satellite without incidence angle or interferometric coherence. We scored %
vegetation pixels only, did not ablate the gate or the auxiliary loss, and did not compare with a seasonal S1
composite or a terrain-only baseline. Early fusion and the Bouconne control have one seed each, and the season %
subsets one to three seeds. Every best checkpoint came from the last 1000 of the 8000 training %
steps, so longer training could lower all errors and might change the gains.

\section{Conclusion}\label{sec:conclusion}

We measured what S1 time series add to THREASURE-Net, an S2 time-series canopy-height model trained on airborne
LiDAR, with SCION, which grafts a per-pass S1 branch onto it through gated residual fusion. With all 12 clear dates,
SCION lowered the %
MAE of a strong S2-only model by 15\% at Landes, 4.7\% at Bouconne, and 3.7\% at G\'erardmer. With date dropout, %
the gain grew to 23\%, 9.8\%, and 6.7\% with one date. The gain was largest in the continuous plantation and in the
tallest stands. Two controls, applicable to other fusion studies, tested where the gain comes from. A shuffled-S1
control indicated that it comes from location-matched radar, not from added capacity. With the S2 series fixed, radar
from the optical period alone kept about two thirds of the Landes gain, so that gain is not a season artifact, and %
less than half of the smaller Bouconne gain. SCION also beat early fusion (one seed), which saw fewer radar passes. %
More sites, more seeds per pass subset, and the six-day repeat of the restored two-satellite constellation~\cite{esa2026s1mission} would show
how the gain depends on landscape and pass count. %

\section*{Acknowledgment}
LiDAR HD data are produced by IGN and distributed under Etalab's Licence Ouverte~2.0. This work contains modified Copernicus Sentinel data (2022 and %
2023). The Sentinel-1 RTC (processed by Catalyst, CC~BY~4.0) and Sentinel-2 Level-2A collections were %
accessed through the Microsoft Planetary Computer. The author thanks the authors of
THREASURE-Net~\cite{kalinicheva2026superresolved} for making their implementation publicly available, and A.~Bouzaouit for discussions and comments on the
manuscript. During the
preparation of this work, the author used Claude (Anthropic) to assist in writing portions of the research code
and to review the manuscript. The original draft was written by the author. Following this assistance, the author
reviewed and revised the manuscript and takes full responsibility for the content of the publication. %

\bibliographystyle{IEEEtran}
\bibliography{refs}

\end{document}


\title{Supplementary Material for ``What Sentinel-1 Adds to Dense Sentinel-2
Time Series for Canopy Height Mapping''}
\author{Mohamed~Alimoussa\\[0.2ex]{\small Institut Cl\'ement Ader (ICA), Universit\'e de Toulouse, 31000 Toulouse, France, \mbox{malimoussa@insa-toulouse.fr}}}
\maketitle

\begin{figure}[!h]
\centering
\includegraphics[width=\textwidth]{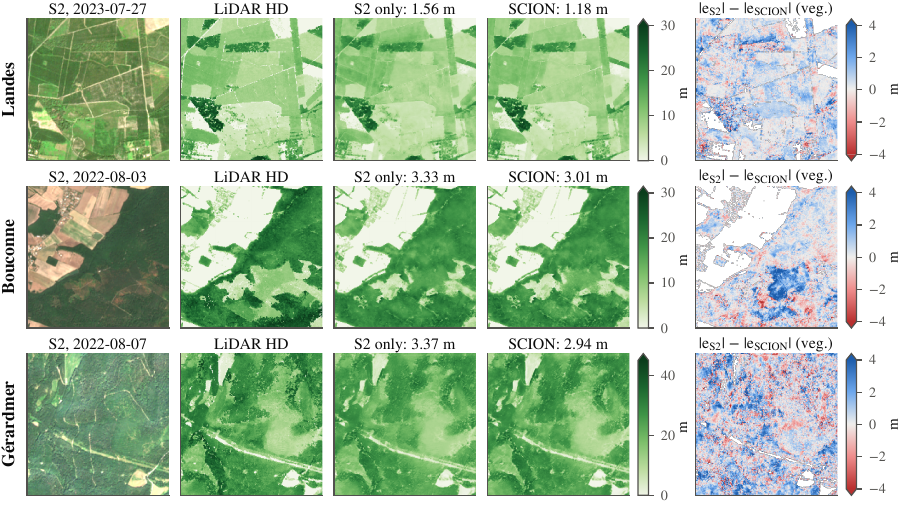}
\caption{Example 2~km test blocks: Landes block 81 (top), Bouconne block 72 (middle), and G\'erardmer block 9 (bottom), %
seed-0 models without date dropout, $k=12$. These are not typical blocks: at each site, the block has the largest
three-seed gain among the test blocks with at least the median number of vegetation pixels. From left: S2 true color, %
LiDAR HD reference height, S2-only and SCION predictions with their MAE on vegetation pixels, and change in absolute
error $|e_{\mathrm{S2}}|-|e_{\mathrm{SCION}}|$ on vegetation pixels (blue: error reduced by SCION). The height
scale of G\'erardmer extends to 45~m. Maps recomputed on the CPU match the evaluation within 0.009~m.} %
\label{fig:maps}
\end{figure}

\begin{figure}[!h]
\centering
\includegraphics[scale=1.5]{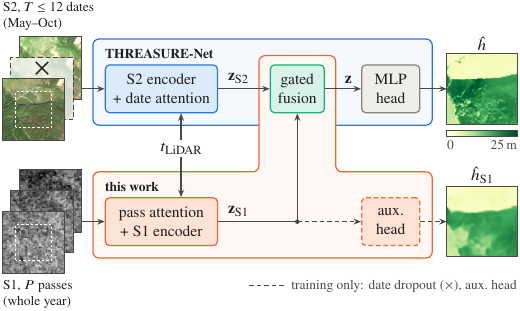}
\caption{Simplified view of SCION, on one Landes test window (real inputs and outputs of the date-dropout %
model, seed~0, all 12 dates). THREASURE-Net (blue) encodes the S2 series of $T\le12$ dates into $\mathbf{z}_{\mathrm{S2}}$. %
The S1 branch (orange) encodes all $P$ S1 passes of the LiDAR year into $\mathbf{z}_{\mathrm{S1}}$. A gated residual
fusion adds it to $\mathbf{z}_{\mathrm{S2}}$ before the head, which predicts the canopy height $\hat{h}$ on the 640~m %
core (dashed square). Both attentions are queried by the LiDAR acquisition day $t_{\mathrm{LiDAR}}$. Dashed parts serve
training only: date dropout (crossed date) and an auxiliary head that predicts $\hat{h}_{\mathrm{S1}}$ from S1 alone.
The detailed version is in the Method section of the paper.}
\label{fig:arch-simple}
\end{figure}

\begin{figure}[!h]
\centering
\includegraphics[width=\textwidth]{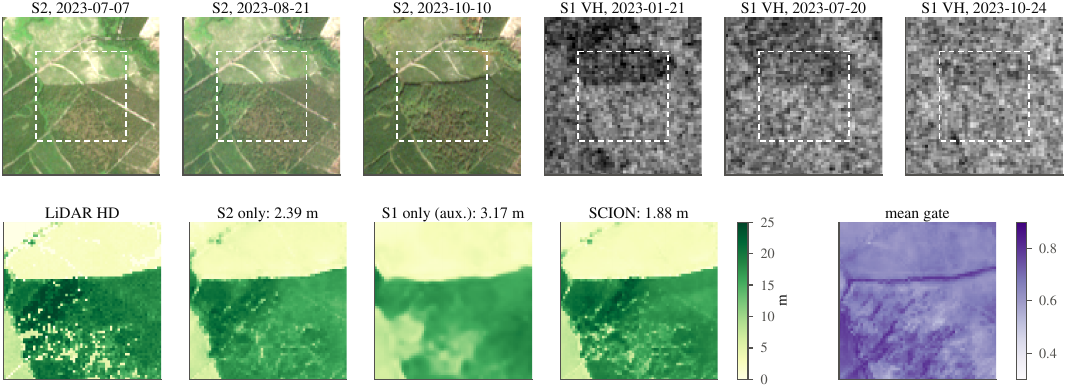}
\caption{Inputs and outputs of the Landes window of Fig.~\ref{fig:arch-simple}. Top: three of the 12 S2 dates (true
color) and three of the 87 S1 passes (VH backscatter, $-22$ to $-8$~dB) over the 1.12~km input window; dashed squares %
mark the 640~m core. Bottom, on the core: LiDAR HD reference height, predictions of the S2-only model, of the auxiliary %
head of SCION (S1 alone), and of SCION, each with its MAE on vegetation pixels, and the gate of SCION averaged over
channels. Date-dropout models, seed~0, all 12 dates. The window was chosen for its varied %
canopy height, without regard to the gain. The MAEs of a single window only illustrate the site-level results.}
\label{fig:window}
\end{figure}